\documentclass[10pt,twocolumn]{article}

\usepackage[letterpaper,top=0.85in,bottom=0.9in,left=0.75in,right=0.75in,columnsep=0.25in]{geometry}
\usepackage{times}
\usepackage{microtype}
\usepackage{graphicx}
\usepackage{subcaption}
\usepackage{booktabs}
\usepackage{tabularx}
\usepackage[table]{xcolor}
\usepackage{amsmath}
\usepackage{amssymb}
\usepackage{mathtools}
\usepackage{amsthm}
\usepackage[round,authoryear]{natbib}
\usepackage{url}
\usepackage[colorlinks=true,citecolor=blue!55!black,linkcolor=blue!55!black,urlcolor=blue!55!black]{hyperref}

\hypersetup{
  pdftitle={OpenFuse: An Extensible, Zero-Retraining Framework for Pathology Foundation Model Fusion},
  pdfauthor={Shiquan Ai, Jun Shi, Hexiang Mao, Wenhua Zhang},
  pdfsubject={Preprint},
  pdfkeywords={Computational Pathology, Foundation Models, Feature Fusion, Zero-Retraining}
}

\begin{document}

\twocolumn[
  \begin{center}
    {\Large\bfseries OpenFuse: An Extensible, Zero-Retraining Framework for\\[3pt]
    Pathology Foundation Model Fusion\par}
    \vskip 0.16in
    {\normalsize\bfseries
      Shiquan Ai\textsuperscript{1}\quad
      Jun Shi\textsuperscript{2}\quad
      Hexiang Mao\textsuperscript{1}\quad
      Wenhua Zhang\textsuperscript{1,*}\par}
    \vskip 0.08in
    {\small
      \textsuperscript{1}School of Future Technology, Shanghai University, Shanghai, China\\
      \textsuperscript{2}School of Communication and Information Engineering, Shanghai University, Shanghai, China\\
      \textsuperscript{*}Corresponding author: \texttt{wenhua-zhang@shu.edu.cn}\par}
    \vskip 0.16in
  \end{center}

  \begin{center}
    \begin{minipage}{0.92\textwidth}
      \small
      \noindent\textbf{Abstract.}\hspace{0.5em}Pathology foundation models (PFMs) are evolving rapidly, yet diverse pre-training paradigms and datasets yield complementary representations with no single model dominating all tasks---motivating extensible multi-PFM fusion. However, existing fusion frameworks rely on fixed, model-specific projections, requiring architectural changes and costly retraining to incorporate emerging PFMs. Directly inserting unseen PFMs also degrades performance due to cross-space misalignment, while indiscriminately aggregating raw features compounds model-specific noise and artifacts. To address these challenges, we propose OpenFuse, a zero-retraining, plug-and-play multi-PFM fusion framework with three core components: (1) a weight-shared, dimension-agnostic SequenceEncoder that maps arbitrary-dimensional embeddings into a unified space; (2) a Translator that aligns unseen PFM features into the base fusion space without retraining; and (3) a Common-Unique disentanglement mechanism that absorbs model-specific noise into a training-only Unique branch discarded at inference. Across five computational pathology benchmarks, OpenFuse consistently outperforms existing baselines in the closed-set setting. More importantly, when plugging in three unseen PFMs with frozen fusion weights and zero retraining, OpenFuse further improves average ACC by 1.79 pp (to 73.30\%) and Macro-F1 by 1.66 pp (to 65.30\%), demonstrating efficient extensibility in the rapidly evolving PFM ecosystem.
    \end{minipage}
  \end{center}
  \vskip 0.22in
]

\begin{figure}[t]
  \centering
  \makebox[\columnwidth][c]{\includegraphics[width=1.08\columnwidth]{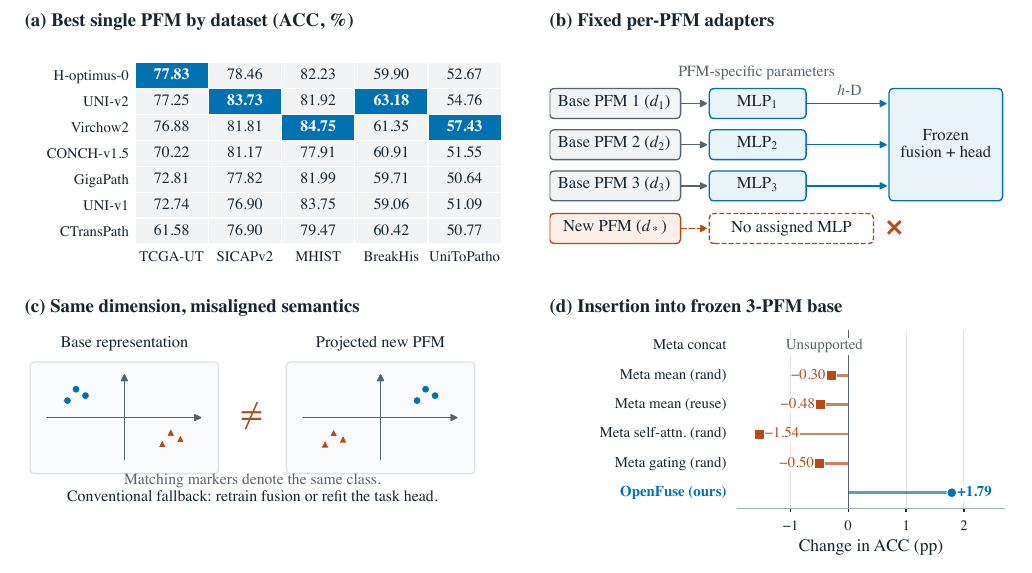}}
  \caption{Motivation for extensible multi-PFM fusion. (a) No single PFM dominates all datasets. (b) Per-PFM adapters cannot accommodate new PFMs without modifying the architecture. (c) Matching feature dimensions do not imply aligned semantics. (d) OpenFuse improves ACC when an unseen PFM is inserted into a frozen three-PFM fusion model.}
  \label{fig:motivation}
\end{figure}

\section{Introduction}

In recent years, numerous pathology foundation models (PFMs)---such as CTransPath~\cite{wang2022ctranspath}, UNI~\cite{chen2024uni}, Virchow2~\cite{zimmermann2024virchow2}, GigaPath~\cite{xu2024gigapath}, CONCH-v1.5~\cite{lu2024conch,ding2024titan}, and H-optimus-0~\cite{saillard2024hoptimus0}---have emerged in computational pathology. Trained under diverse self-supervised or vision-language paradigms across varied datasets, these PFMs naturally learn distinct representations. As illustrated in Fig.~\ref{fig:motivation}(a), no single PFM achieves the best performance across all benchmarks. Moreover, even on the same task, different PFMs tend to capture complementary information. Consequently, multi-PFM feature fusion has become an important direction for leveraging this complementary information to enhance predictive performance. Meanwhile, increasingly capable PFMs are emerging at a rapid pace. This rapid iteration forces static fusion frameworks---which rely on a fixed set of models---to undergo costly retraining whenever incorporating stronger PFM features, creating an urgent demand for lightweight, plug-and-play frameworks capable of seamlessly integrating emerging PFMs.

However, existing multi-PFM feature fusion frameworks face three limitations when confronted with a rapidly developing PFM ecosystem. First, \textbf{weak architectural extensibility}. Because different PFMs produce embeddings of varying dimensions, existing frameworks assign a distinct linear projection layer or MLP adapter to each PFM to map features into a shared dimension (Fig.~\ref{fig:motivation}(b)). Incorporating a new PFM with an unseen feature dimension therefore requires changing the framework architecture and retraining the fusion backbone. Second, \textbf{lack of plug-and-play capability}. Even when feature dimensions match, an unseen PFM's representation lies in an unlearned and misaligned space for the currently trained fusion framework (Fig.~\ref{fig:motivation}(c)). Directly integrating such features induces severe feature conflict and performance degradation; as shown in Fig.~\ref{fig:motivation}(d), naive insertion into a frozen three-PFM base causes existing Meta Encoder baselines~\cite{gao2026metaencoder} to drop by $0.30$ to $1.54$ percentage points (pp) in accuracy, still requiring costly end-to-end retraining. Third, \textbf{information entanglement}. Most existing methods use purely ``additive'' feature aggregation (e.g., concatenation, averaging, or attention pooling) without explicitly separating shared discriminative semantics from model-specific biases. Indiscriminately stacking features inadvertently compounds redundant noise and harmful signals---such as stain variations or artifacts~\cite{tellez2019quantifying}---across PFMs, diluting key diagnostic cues.

To address these limitations, we propose OpenFuse, a zero-retraining, plug-and-play multi-PFM fusion framework. First, we devise a shared, dimension-agnostic SequenceEncoder that treats different feature embeddings as 1D sequences to unify arbitrary-dimensional features into a shared dimension without any architectural changes or retraining. Second, despite representation shifts across PFMs, they share a consistent underlying semantic understanding of the same pathology image~\cite{huh2024platonic}. We therefore introduce a lightweight Translator to align unseen PFM features with the existing fusion space without updating the frozen backbone or task head, enabling low-cost, zero-retraining extensibility. Third, rather than performing purely additive aggregation, effective fusion requires ``selective subtraction'' to suppress model-specific interference. To this end, we incorporate an explicit Common-Unique Disentanglement mechanism that separates model-specific noise into a Unique branch and discards it at inference time, preserving cross-model complementarity while mitigating feature redundancy.

We extensively evaluate OpenFuse across five computational pathology classification benchmarks. Under the standard closed fusion setting, OpenFuse consistently outperforms strong Meta Encoder baselines across all metrics. More importantly, when plugging three unseen PFMs into a frozen three-PFM fusion base with zero retraining, OpenFuse further boosts average accuracy (ACC) by 1.79 pp (to 73.30\%) and Macro-F1 by 1.66 pp (to 65.30\%)---standing in sharp contrast to existing baselines that suffer consistent performance drops (Fig.~\ref{fig:motivation}(d)). We further validate its generalization on two continuous regression tasks and a cross-center out-of-distribution (OOD) benchmark, where OpenFuse consistently preserves these zero-retraining gains. Our main contributions are summarized as follows:

\begin{itemize}
  \item \textbf{Extensible Multi-PFM Fusion Paradigm:} We identify the structural, semantic, and denoising bottlenecks of static fusion methods in the rapidly evolving PFM ecosystem, and propose OpenFuse, a zero-retraining, plug-and-play fusion framework.
  \item \textbf{Modular Architecture for Unification, Alignment, and Denoising:} We design a dimension-agnostic SequenceEncoder for zero-modification feature unification, a zero-retraining Translator for cross-PFM semantic alignment, and an explicit Common-Unique Disentanglement mechanism that performs inference-time ``subtraction'' to suppress model-specific noise.
  \item \textbf{Comprehensive Empirical Validation:} Across five classification benchmarks, OpenFuse consistently outperforms strong baselines in closed fusion and delivers substantial zero-retraining gains (+1.79 pp ACC and +1.66 pp Macro-F1) when dynamically incorporating unseen PFMs. These gains further generalize to two regression tasks and a cross-center OOD benchmark.
\end{itemize}

\section{Related Work}

\subsection{Pathology Foundation Models}

Self-supervised pretraining on large-scale histopathology corpora has transformed computational pathology (CPath) from task-specific convolutional networks to general-purpose pathology foundation models (PFMs). Early domain-specific backbones such as CTransPath~\cite{wang2022ctranspath} demonstrated that histopathology-tailored self-supervised learning substantially outperforms ImageNet pretraining across patch and slide-level benchmarks. Subsequent vision PFMs scaled both model capacity and pretraining cohorts to hundreds of thousands or millions of whole-slide images (WSIs), including UNI~\cite{chen2024uni}, Prov-GigaPath~\cite{xu2024gigapath}, Virchow and Virchow2~\cite{vorontsov2024virchow,zimmermann2024virchow2}, and H-optimus-0~\cite{saillard2024hoptimus0}. In parallel, vision-language PFMs such as PLIP~\cite{huang2023plip} and CONCH~\cite{lu2024conch} aligned histological morphology with pathology text to support multimodal retrieval and zero-shot recognition.

Despite this rapid progress, no single PFM uniformly dominates across all organs, staining protocols, and clinical tasks~\cite{gao2026metaencoder}. Because PFMs differ in backbone architecture, pretraining data distribution, magnification coverage, and self-supervised objectives, they produce representations with heterogeneous embedding dimensions (ranging from 768 to 2,560) and complementary inductive biases. Consequently, committing a clinical pipeline to a single PFM risks suboptimal generalization, while the continuous release of stronger models quickly renders static single-model deployments obsolete.

\subsection{Multi-PFM Fusion in Computational Pathology}

To exploit complementary representations without retraining upstream encoders or pooling restricted pretraining data, recent studies have shifted toward leveraging frozen embeddings from multiple PFMs. At the feature level, \textbf{Meta-Encoder}~\cite{gao2026metaencoder} systematically benchmarked frozen PFM integration---spanning concatenation, mean pooling, gating, and self-attention---across cancer subtyping, spatial transcriptomics, and molecular prediction, showing that multi-PFM fusion mitigates model-selection risk on complex tasks. To further separate shared morphological signal from model-specific bias, \textbf{FM\boldmath$^2$}~\cite{yu2025fm2} introduced a consensus-divergence disentanglement architecture that aligns cross-model consensus while preserving model-specific representations. At the slide level, Wang et al.~\cite{wang2024oneslide} unified complementary PFM views across slides, \textbf{MEC}~\cite{chen2026mec} treated frozen PFMs as independent multiple-instance experts aggregated via stochastic evidence masking and residual logits, and \textbf{COBRA}~\cite{lenz2025cobra} learned an unsupervised foundation-model-agnostic slide encoder capable of ingesting unseen patch extractors. Taking a late-fusion perspective, Huang et al.~\cite{huang2026logitfusion} proposed plug-and-play logit fusion, combining sample-adaptive predictions from independently trained downstream models without feature-space retraining.

Despite these advances, existing methods still face fundamental extensibility bottlenecks for open-set multi-PFM fusion. Supervised feature-level frameworks---including Meta-Encoder, FM$^2$, and multi-expert WSI aggregators---remain \textbf{static and closed-set}: they allocate dedicated per-PFM projections whose input parameters scale linearly ($O(M)$) with the number of models, and incorporating any unseen PFM requires architectural modification and full retraining. While \textbf{COBRA}~\cite{lenz2025cobra} supports unseen patch encoders in a model-agnostic manner, it produces slide representations per encoder rather than performing joint multi-PFM feature fusion to combine complementary backbones. Conversely, plug-and-play logit fusion~\cite{huang2026logitfusion} avoids joint feature retraining, yet still requires training a separate labeled downstream predictor for every incoming PFM before its logits can be fused. \textbf{OpenFuse} bridges these gaps by replacing per-PFM adapters with a single weight-shared $O(1)$-parameter \texttt{SequenceEncoder}, using gradient-isolated \texttt{Common-Unique} training solely as an auxiliary regularizer with zero-overhead \texttt{Common-Only} inference, and registering arbitrary unseen PFMs directly into a frozen feature-level fusion head without any labels or parameter updates.

\subsection{Latent Space Alignment and Zero-Shot Model Stitching}

Connecting independently trained neural representations without end-to-end retraining has been studied through model stitching~\cite{lenc2015understanding,bansal2021revisiting} and latent space communication. Classic alignment methods compare or map representation spaces via linear regression, orthogonal Procrustes transformations, or centered kernel alignment (CKA)~\cite{kornblith2019cka}. More recently, \textbf{Relative Representations}~\cite{moschella2023relative} showed that independently trained encoders preserve pairwise similarity geometry, enabling zero-shot model stitching by encoding inputs relative to a shared set of reference samples. Building on this insight, \textbf{Latent Space Translation}~\cite{maiorca2023latent} demonstrated that semantic alignment over paired reference samples allows direct algebraic translation between distinct latent spaces without re-optimizing downstream decoders.

While these methods establish the feasibility of zero-shot cross-space alignment, directly applying them to open-set multi-PFM fusion faces two practical limitations. Relative representations alter the downstream input geometry from absolute embeddings to sample-similarity coordinates, requiring the fusion backbone itself to be redesigned around relative inputs. Meanwhile, closed-form linear or orthogonal estimators (such as Ridge or Procrustes) rely purely on unsupervised geometric reconstruction and struggle to bridge high-dimensional, non-isometric PFM embedding spaces without task-aware calibration. In contrast, our bidirectional \texttt{Translator} is meta-trained on the base PFMs with joint task supervision and prediction-consistency regularization, yet operates purely in evaluation mode at deployment---predicting an affine alignment from paired unlabeled \textbf{reference samples} toward a pre-cached base target to plug arbitrary unseen PFMs directly into a frozen multi-PFM fusion head with zero parameter updates.

\setcounter{equation}{0}
\section{Method}

\begin{figure*}[t]
  \centering
  \includegraphics[width=\textwidth]{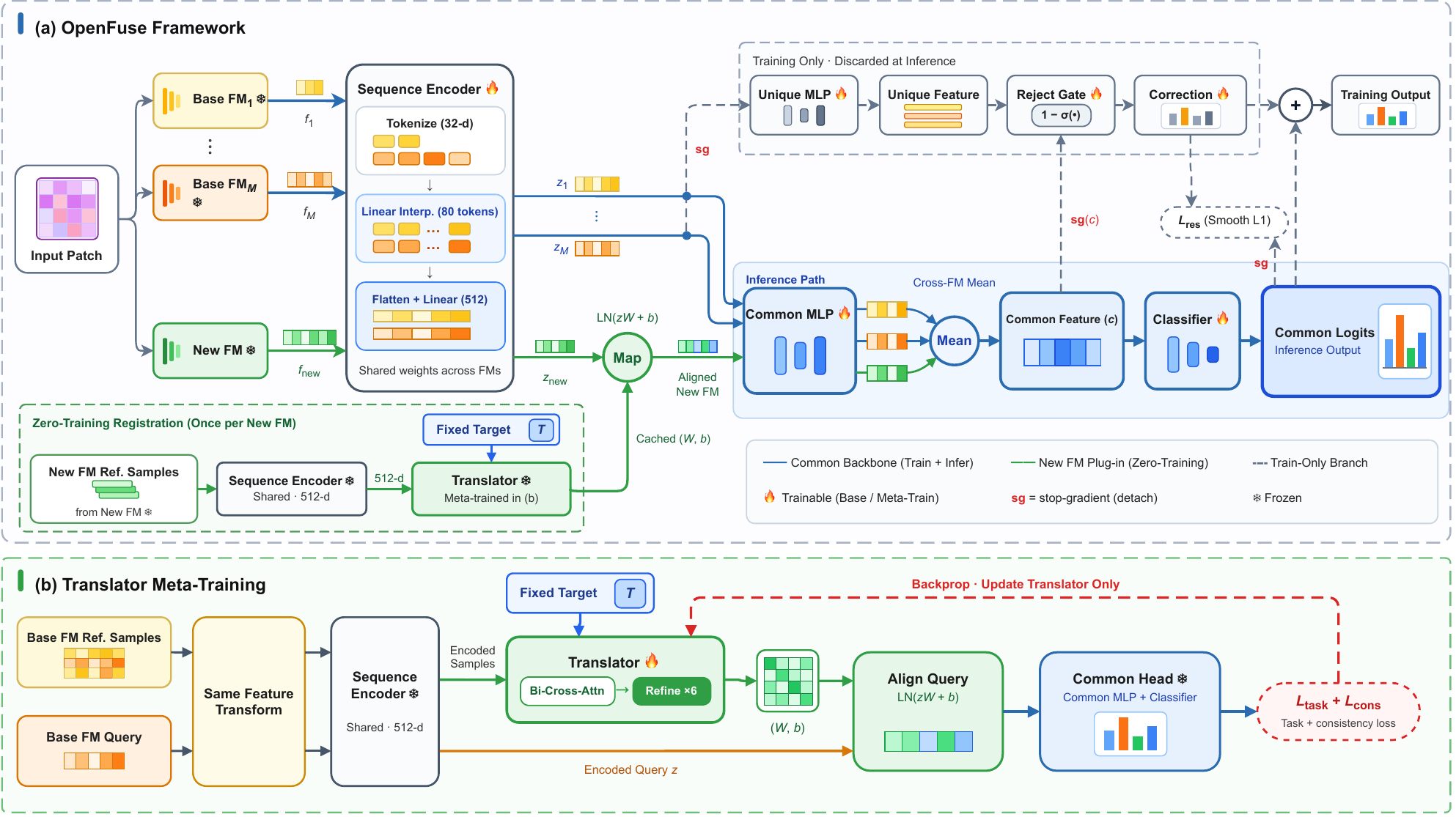}
  \caption{\textbf{Overview of OpenFuse.} \textbf{(a) OpenFuse Framework:} Heterogeneous frozen PFM embeddings are mapped into a unified 512-D space via a weight-shared \texttt{SequenceEncoder}. During base training, a gradient-isolated (\texttt{sg}) \texttt{Unique + Reject} auxiliary branch absorbs model-specific residuals and is discarded at inference (\texttt{Common-Only} inference). At deployment, any unseen PFM is registered once in evaluation mode using unlabeled reference samples and the frozen \texttt{Translator} to cache $(W, b)$ with zero gradient updates. \textbf{(b) Translator Meta-Training:} With the base model frozen, \texttt{Translator} is trained strictly on base PFMs under shared synthetic feature transforms using bidirectional channel cross-attention and 6-step residual refinement.}
  \label{fig:framework}
\end{figure*}

\subsection{Problem Formulation and Framework Overview}

\textbf{Problem Formulation:} Let $\mathcal{M}_{\text{base}} = \{1, \dots, M\}$ denote a set of $M$ frozen upstream pathology foundation models (PFMs). Given an input tissue patch $x$, each PFM $m \in \mathcal{M}_{\text{base}}$ extracts a frozen embedding $f_m(x) \in \mathbb{R}^{d_m}$, where feature dimensions $d_m$ vary heterogeneously across models. Using a labeled training set $\mathcal{D}_{\text{train}} = \{(x_i, y_i)\}_{i=1}^{N}$, conventional multi-PFM fusion methods learn model-specific projection heads tightly coupled to $\mathcal{M}_{\text{base}}$; consequently, incorporating any unseen PFM requires architectural modification and full retraining. In contrast, we formulate \textbf{zero-retraining open-set PFM fusion}: our goal is to train a fusion system on $\mathcal{M}_{\text{base}}$ that achieves strong closed-set accuracy while enabling arbitrary unseen PFMs $m_{\text{new}} \notin \mathcal{M}_{\text{base}}$ to be dynamically plugged in at deployment without any parameter updates, relying solely on a small set of unlabeled \textbf{reference samples} $\mathcal{X}_{\text{ref}}$.

\textbf{Framework Overview:} As depicted in Fig.~\ref{fig:framework}, OpenFuse comprises three sequential components:

\textit{Step 1 (Dimension Unification, Sec.~3.2.1):} A single weight-shared \texttt{SequenceEncoder} maps arbitrary-dimensional embeddings $f_m \in \mathbb{R}^{d_m}$ into a unified $D$-dimensional space ($D = 512$), keeping input encoding parameters strictly $O(1)$ with respect to the number of PFMs.

\textit{Step 2 (Cross-Space Alignment and Zero-Retraining Registration, Sec.~3.2.2):} To align unseen PFMs into the shared base space, a bidirectional \texttt{Translator} predicts a cross-space affine transformation $(W, b)$ toward a pre-cached base target $T$. After base training, \texttt{Translator} is meta-trained strictly on $\mathcal{M}_{\text{base}}$ and $\mathcal{D}_{\text{train}}$ with the base fusion model frozen (Fig.~\ref{fig:framework}(b)). At deployment, both the base model and \texttt{Translator} remain completely frozen; registering an unseen PFM $m_{\text{new}}$ requires only a single forward pass of $m_{\text{new}}$ over $\mathcal{X}_{\text{ref}}$ to compute and cache $(W_{\text{new}}, b_{\text{new}})$ (Fig.~\ref{fig:framework}(a)).

\textit{Step 3 (Disentangled Fusion and Common-Only Inference, Sec.~3.2.3):} Unified base embeddings---together with aligned embeddings from any registered unseen PFMs---are aggregated by the \texttt{Common-Unique} fusion module. During base training on $\mathcal{M}_{\text{base}}$, a gradient-isolated \texttt{Unique} branch and \texttt{Reject} gate absorb PFM-specific residuals and noise, encouraging a cleaner shared \texttt{Common} representation. At inference, all auxiliary branches are discarded (\textbf{\texttt{Common-Only}} inference), directly averaging base and newly registered PFMs in the \texttt{Common} pathway with zero extra overhead.

\subsection{OpenFuse for Zero-Retraining Open-Set PFM Fusion}

\subsubsection{Dimension-Agnostic Sequence Encoder}

Given a batch of heterogeneous frozen embeddings $F_m \in \mathbb{R}^{B \times d_m}$ from PFM $m$ (where each sample row $f_m \in \mathbb{R}^{d_m}$ may have a distinct dimensionality), we first map all features into a unified $D$-dimensional space ($D = 512$) through a single weight-shared \texttt{SequenceEncoder}, as illustrated in Fig.~\ref{fig:framework}(a). First, to align numerical scales across PFMs, we apply parameter-free per-sample LayerNorm to each embedding, obtaining $\bar{f}_m = \operatorname{LN}(f_m) \in \mathbb{R}^{d_m}$. Next, along the feature dimension, we partition each normalized vector $\bar{f}_m$ into non-overlapping chunks of width $d_t = 32$; if $d_m$ is not divisible by $d_t$, we right-pad $\bar{f}_m$ with zeros prior to reshaping, yielding a variable-length sequence of $L_m = \lceil d_m / d_t \rceil$ tokens (e.g., $L_m = 24$ for 768-D embeddings and $L_m = 80$ for 2560-D embeddings). Because $L_m$ varies across PFMs, we then apply 1D linear interpolation along the token axis to standardize every feature sequence to a fixed length of $L = 80$ tokens:
\begin{equation}
\begin{aligned}
S_m &= \operatorname{Reshape}\!\big(\operatorname{Pad}(\bar{f}_m,\, L_m d_t)\big) \in \mathbb{R}^{L_m \times d_t}, \\
\tilde{S}_m &= \operatorname{Interp}_{L}(S_m) \in \mathbb{R}^{L \times d_t},
\end{aligned}
\end{equation}
where $\operatorname{Interp}_{L}(\cdot)$ linearly interpolates the token sequence from $L_m$ to $L$ tokens. Choosing $L = 80$ accommodates the highest-dimensional PFM in our suite (2560-D, $2560/32 = 80$) as an exact identity mapping---avoiding information loss from downsampling---while smoothly interpolating shorter sequences to the same length. During training only, we apply 1D token-level dropout ($p = 0.15$) to $S_m$ prior to interpolation, randomly zeroing entire $d_t$-dimensional token blocks to discourage memorizing fixed channel positions of the base PFMs; this regularization is disabled during inference and new-PFM registration. Finally, $\tilde{S}_m$ is flattened into $\mathbb{R}^{L d_t}$ ($L d_t = 2560$) and projected into the shared embedding space through a single linear layer:
\begin{equation}
z_m = W_{\text{enc}}\operatorname{Flatten}(\tilde{S}_m) + b_{\text{enc}} \in \mathbb{R}^{D},
\end{equation}
where $W_{\text{enc}} \in \mathbb{R}^{D \times L d_t}$ and $b_{\text{enc}} \in \mathbb{R}^{D}$ are the sole learnable parameters of \texttt{SequenceEncoder} ($2560 \times 512 + 512 \approx 1.31\text{M}$), shared across all base and unseen PFMs. Consequently, \texttt{SequenceEncoder} maintains $O(1)$ parameter complexity across PFMs and natively accommodates any unseen dimension $d_{\text{new}}$, providing a unified interface for downstream alignment and fusion.

\subsubsection{Bidirectional Translator and Zero-Retraining Registration}

Although \texttt{SequenceEncoder} maps every PFM into a uniform $D$-dimensional space ($D = 512$), embeddings from an unseen PFM reside in an unaligned coordinate system relative to the base models. Rather than translating individual test patches with a heavy per-sample network, \texttt{Translator} acts as a lightweight \textbf{parameter generator}: given $K$ unlabeled reference samples $\mathcal{X}_{\text{ref}}$, it predicts a cross-space affine alignment $(W, b)$ with $W \in \mathbb{R}^{D \times D}$ and $b \in \mathbb{R}^{D}$ toward a pre-cached, centered fixed target $T \in \mathbb{R}^{K \times D}$ (the mean encoded representation of $\mathcal{M}_{\text{base}}$ on $\mathcal{X}_{\text{ref}}$) in a single forward pass.

\textbf{Translator Meta-Training.} After base fusion training, we freeze \texttt{SequenceEncoder} and the \texttt{Common} head and optimize only \texttt{Translator} strictly on $\mathcal{M}_{\text{base}}$ and $\mathcal{D}_{\text{train}}$, following the data flow in Fig.~\ref{fig:framework}(b). At each step, we sample a base PFM and take both its unlabeled reference samples $\mathcal{X}_{\text{ref}}$ and a labeled query mini-batch. To simulate unseen coordinate spaces without accessing held-out PFMs, we apply the \textbf{same} random feature transform jointly to the reference samples and queries, such as random orthogonal rotation, random-width projection, or low-rank perturbation, and pass both transformed blocks through the frozen \texttt{SequenceEncoder} to obtain encoded reference samples $Z_{\text{ref}} \in \mathbb{R}^{K \times D}$ and encoded queries $z \in \mathbb{R}^{D}$.

Given the encoded reference samples $Z_{\text{ref}}$ and the fixed target $T$, \texttt{Translator} predicts an alignment $(W, b)$ that maps incoming features into the base space. We first center $Z_{\text{ref}}$ by subtracting its channel mean $\mu \in \mathbb{R}^{D}$ and apply row-wise $\ell_2$ normalization to obtain $\hat{Z} \in \mathbb{R}^{K \times D}$---removing global mean shift and sample-level scale discrepancies---and then compute $W$ in two steps so that $\hat{Z}W \approx T$:

\textbf{Coarse alignment via bidirectional channel cross-attention.} Rather than attending over patches, we transpose $\hat{Z}$ and $T$ into $\mathbb{R}^{D \times K}$, where the $i$-th row represents the $i$-th feature channel and its $K$ entries record that channel's responses across the $K$ reference samples. Both matrices are then projected into a shared $d_a$-dimensional space ($d_a = 128$), reducing computational cost while standardizing the channel descriptor dimension across different reference set sizes $K$. These projected channel descriptors then pass through two bidirectional channel cross-attention layers. In each layer, the source channels query the target channels to locate their semantically closest counterparts in the base space, while the target channels symmetrically query the source channels in return to mutually align both representations, yielding updated descriptors $X, R \in \mathbb{R}^{D \times d_a}$. From $X$ and $R$, we compute a coarse alignment matrix $W_0$ as:
\begin{equation}
W_0 = \operatorname{Linear}(X) + \frac{X R^{\top}}{\sqrt{d_a}} \in \mathbb{R}^{D \times D}.
\end{equation}

\textbf{Fine alignment via unrolled residual refinement.} Because attention yields only a coarse estimate, we iteratively refine $W_0$ over $S = 6$ steps. Crucially, $W$ is an intermediate tensor predicted on the fly; thus, every step---computing the residual, forming the update, and refining $W$---consists purely of standard forward-pass matrix operations with no backpropagation during registration. Let $V \in \mathbb{R}^{K \times D}$ be the centered target obtained by passing $T$ through a lightweight residual MLP, adapting the fixed target to be more task-oriented. At each step $s = 1, \dots, S$, we compute the alignment residual $E_s$ and apply a learned update analogous to a least-squares gradient step on $\|V - \hat{Z}W\|_F^2$:
\begin{equation}
\begin{aligned}
E_s &= \operatorname{LN}(V - \hat{Z} W_{s-1}), \\
U_s &= \hat{Z}^{\top}\!\big(E_s + \phi_{\text{mix}}(E_s)\big),
\end{aligned}
\end{equation}
\begin{equation}
W_s = W_{s-1} + \sigma(g_s) \odot \big(\sqrt{D}\,\operatorname{Norm}_{\text{col}}(U_s)\big),
\end{equation}
where $\phi_{\text{mix}}$ is a bottleneck channel-mixing MLP, $\operatorname{Norm}_{\text{col}}(\cdot)$ performs column-wise $\ell_2$ normalization, and $\sigma(g_s) \in (0, 1)^{D}$ is a learnable per-channel step gate (broadcast across rows).

Finally, we set $W = W_S$ and $b = -\mu W$---so that $zW + b = (z - \mu)W$ natively centers incoming embeddings---and map any encoded query $z$ into the base space via:
\begin{equation}
\label{eq:align}
\tilde{z} = \operatorname{LN}(z W + b).
\end{equation}
During meta-training, $\tilde{z}$ is passed to the frozen \texttt{Common} head, and only \texttt{Translator} is updated using the task loss $\mathcal{L}_{\text{task}}$ (label-smoothed cross-entropy for classification; MSE for regression) plus a consistency loss $\mathcal{L}_{\text{cons}}$ matching the frozen \texttt{Common} head's predictions on unperturbed base features (KL divergence for classification; MSE for regression):
\begin{equation}
\mathcal{L}_{\text{trans}} = \mathcal{L}_{\text{task}} + \mathcal{L}_{\text{cons}}.
\end{equation}

\textbf{Zero-Retraining Registration and Inference.} At deployment, all modules---including \texttt{Translator}---remain completely frozen in evaluation mode. Once per unseen PFM $m_{\text{new}}$, its unlabeled reference samples $\mathcal{X}_{\text{ref}}$ are passed through \texttt{SequenceEncoder} and \texttt{Translator} together with $T$ in a single forward pass to compute and cache $(W_{\text{new}}, b_{\text{new}})$ with zero gradient updates (single-view, $\times 1$). To recover information lost in a single compression pass and reduce single-view alignment variance, multi-view registration ($\times 4$) applies three fixed-seed channel permutations to the raw embeddings alongside the original channel order (four views in total), passing each view's reference samples through the frozen \texttt{SequenceEncoder} and \texttt{Translator} to cache four parameter pairs $\{(W_{\text{new}}^{(v)}, b_{\text{new}}^{(v)})\}_{v=1}^{4}$ with no extra trainable parameters. During inference, each input patch is encoded by the base PFMs and $m_{\text{new}}$ through \texttt{SequenceEncoder}: under $\times 1$, $z_{\text{new}}$ is directly aligned via Eq.~(\ref{eq:align}); under $\times 4$, the same four channel permutations are applied to $f_{\text{new}}$ prior to encoding into $\{z_{\text{new}}^{(v)}\}_{v=1}^{4}$, and the resulting aligned views are averaged and normalized:
\begin{equation}
\label{eq:multiview}
\tilde{z}_{\text{new}} = \operatorname{LN}\!\left(\frac{1}{4}\sum_{v=1}^{4}\operatorname{LN}\!\big(z_{\text{new}}^{(v)} W_{\text{new}}^{(v)} + b_{\text{new}}^{(v)}\big)\right).
\end{equation}
The aligned embedding $\tilde{z}_{\text{new}}$ then enters the \texttt{Common} inference path and is averaged with the base PFM representations with negligible runtime overhead.

\subsubsection{Disentangled Fusion and Common-Only Inference}

The encoded embeddings $\{z_1, \dots, z_M\}$ ($z_m \in \mathbb{R}^{D}$) mix cross-PFM shared semantics with model-specific noise. To keep the consensus representation clean and generalizable to unseen PFMs, we adopt an \textbf{asymmetric design} (Fig.~\ref{fig:framework}(a)): an auxiliary \texttt{Unique + Reject} branch absorbs this noise during training and is discarded entirely at inference.

\textbf{Common Pathway.} Active in both training and inference, the \texttt{Common} branch aggregates all available PFMs into a shared consensus prediction:
\begin{equation}
\label{eq:common}
\begin{aligned}
h_m &= \phi_{\text{com}}(z_m), \qquad c = \frac{1}{M}\sum_{m=1}^{M} h_m, \\
\ell_{\text{com}} &= W_{\text{cls}} c + b_{\text{cls}},
\end{aligned}
\end{equation}
where $\phi_{\text{com}}$ is a weight-shared MLP ($\text{Linear} \to \text{LayerNorm} \to \text{GELU}$), $h_m, c \in \mathbb{R}^{D}$ are the per-PFM and cross-PFM consensus representations, and $W_{\text{cls}} \in \mathbb{R}^{C \times D}$, $b_{\text{cls}} \in \mathbb{R}^{C}$ are the task-head parameters producing the common logits $\ell_{\text{com}} \in \mathbb{R}^{C}$ ($C$: output dimension).

\textbf{Training-Only Unique + Reject Pathway.} During training, a gradient-isolated auxiliary branch absorbs model-specific residuals and filters harmful channels against the detached consensus:
\begin{equation}
\begin{aligned}
u_m &= \phi_{\text{uni}}\!\big(\operatorname{sg}(z_m)\big), \\
r_m &= \sigma\!\big(\phi_{\text{rej}}(u_m - \operatorname{sg}(c))\big), \\
\tilde{u}_m &= (1 - r_m) \odot u_m,
\end{aligned}
\end{equation}
where $\operatorname{sg}(\cdot)$ denotes stop-gradient (\textbf{Detach}), $\phi_{\text{uni}}$ is the \texttt{Unique} MLP ($\text{Linear} \to \text{LayerNorm}$), $\phi_{\text{rej}}$ is a linear gate with sigmoid $\sigma(\cdot)$, $r_m \in (0,1)^{D}$ is the channel-wise \textbf{Reject} mask, $\odot$ is element-wise multiplication, and $u_m, \tilde{u}_m \in \mathbb{R}^{D}$ are the raw and filtered residuals. A dedicated correction head $W_{\text{corr}} \in \mathbb{R}^{C \times D}$ maps the averaged residual to $\Delta \ell = W_{\text{corr}}\!\big(\frac{1}{M}\sum_{m=1}^{M}\tilde{u}_m\big) \in \mathbb{R}^{C}$, yielding the training output $\ell_{\text{full}} = \ell_{\text{com}} + \Delta \ell$.

\textbf{Common-Only Inference and Training Objective.} At deployment, the \texttt{Unique + Reject} branch is removed entirely: any newly registered PFM outputs its aligned embedding $\tilde{z}_{\text{new}}$ (Eq.~(\ref{eq:align}) or~(\ref{eq:multiview})) and directly joins the cross-PFM mean in Eq.~(\ref{eq:common}), achieving zero auxiliary overhead and native support for arbitrary PFM counts. During training, we optimize $\mathcal{L}_{\text{base}} = \mathcal{L}_{\text{prior}} + \lambda_{\text{rej}}\mathcal{L}_{\text{rej}} + \mathcal{L}_{\text{res}} + \lambda_{\text{stay}}\mathcal{L}_{\text{stay}} + \lambda_{\text{cap}}\mathcal{L}_{\text{cap}}$, combining class-prior-adjusted task supervision ($\mathcal{L}_{\text{prior}}$, replaced by MSE for regression) with directional reject-gate BCE ($\mathcal{L}_{\text{rej}}$), a SmoothL1 residual target ($\mathcal{L}_{\text{res}}$), a stay penalty on correctly classified samples ($\mathcal{L}_{\text{stay}}$), and a relative norm cap ($\mathcal{L}_{\text{cap}}$), where $\lambda_{\text{rej}}, \lambda_{\text{stay}}, \lambda_{\text{cap}}$ are scalar loss weights.

\begin{table*}[t]
\centering
\caption{\textbf{Comparison of OpenFuse (Base3) against Meta Encoder baselines.} Scores (\%) are equal-weight means across the five patch classification benchmarks. All closed configurations use the same three PFMs (Base3). OpenFuse adopts full training and Common-Only inference. Fixed3 inserts Virchow2, UNI-v2, and H-optimus-0 using four Translator views ($\times 4$) and unlabeled reference samples, while keeping the fusion backbone, Translator, and task head completely frozen. Bold within the matched block marks the best 3-PFM result.}
\label{tab:gen1_meta_main}
\small
\setlength{\tabcolsep}{4.0pt}
\renewcommand{\arraystretch}{1.08}
\begin{tabular*}{\textwidth}{@{\extracolsep{\fill}}llrrrr@{}}
\toprule
Method & PFMs & ACC $\uparrow$ & BACC $\uparrow$ & Macro-F1 $\uparrow$ & Macro-AUC $\uparrow$ \\
\midrule
\multicolumn{6}{@{}l}{\itshape Matched 3-PFM comparison} \\[1pt]
Meta concat & 3 (closed) & 71.40 & 64.70 & 63.51 & 91.28 \\
Meta mean & 3 (closed) & 71.06 & 63.07 & 62.50 & 91.17 \\
Meta self-attn. & 3 (closed) & 70.89 & 63.35 & 62.75 & 91.01 \\
Meta gating & 3 (closed) & 69.90 & 60.82 & 60.34 & 90.29 \\
OpenFuse & 3 (closed) & \textbf{71.51} & \textbf{64.86} & \textbf{63.64} & \textbf{91.61} \\
\midrule
\multicolumn{6}{@{}l}{\itshape Add three PFMs with frozen weights} \\[1pt]
OpenFuse + Fixed3 ($\times$4) & 6 (zero-retraining +3) & \textbf{73.30} & \textbf{66.42} & \textbf{65.30} & \textbf{92.52} \\
\bottomrule
\end{tabular*}
\end{table*}

\begin{table*}[t]
\centering
\caption{\textbf{Single- and multi-PFM zero-retraining insertion on Base3.} Scores (\%) are equal-weight means across the five patch classification benchmarks. All unseen PFMs are registered using Translator ($\times 4$) and unlabeled reference samples with completely frozen weights (no parameter updates) and Common-Only inference. Gains ($\Delta\mathrm{ACC}$) are relative to the 3-PFM Base3 model and computed before rounding. Fixed3 adds Virchow2, UNI-v2, and H-optimus-0; + All four PFMs additionally includes CTransPath. Bold marks the best score per block.}
\label{tab:gen1_single_multi_hotplug}
\small
\setlength{\tabcolsep}{4.0pt}
\renewcommand{\arraystretch}{1.08}
\begin{tabular*}{\textwidth}{@{\extracolsep{\fill}}lrrrrrr@{}}
\toprule
Configuration & \#PFMs & ACC $\uparrow$ & BACC $\uparrow$ & Macro-F1 $\uparrow$ & Macro-AUC $\uparrow$ & $\Delta$ACC (pp) \\
\midrule
\multicolumn{7}{@{}l}{\itshape Single-PFM Insertion} \\[1pt]
Base3 (3-PFM) & 3 & 71.51 & 64.86 & 63.64 & 91.61 & -- \\
+ Virchow2 & 4 & 72.66 & 66.11 & 64.85 & \textbf{92.23} & $+1.15$ \\
+ UNI-v2 & 4 & \textbf{72.88} & \textbf{66.20} & \textbf{65.06} & 92.22 & \boldmath $+1.37$ \\
+ H-optimus-0 & 4 & 72.16 & 65.16 & 63.96 & 91.84 & $+0.65$ \\
+ CTransPath & 4 & 71.22 & 64.08 & 62.98 & 91.49 & $-0.29$ \\
\midrule
\multicolumn{7}{@{}l}{\itshape Multi-PFM Stacking} \\[1pt]
+ Virchow2 + UNI-v2 & 5 & \textbf{73.34} & \textbf{66.65} & \textbf{65.53} & \textbf{92.53} & \boldmath $+1.83$ \\
+ Fixed3 & 6 & 73.30 & 66.42 & 65.30 & 92.52 & $+1.79$ \\
+ All four PFMs & 7 & 72.83 & 65.71 & 64.66 & 92.32 & $+1.32$ \\
\bottomrule
\end{tabular*}
\end{table*}

\section{Experiments \& Results}
\subsection{Datasets}

\begin{table*}[t]
\centering
\caption{\textbf{Patch-level regression.} Her2ST means weight eight held-out patients equally. BreastPathQ means summarize five models scored on the same 185 patches from six slides. Her2ST MSE uses training-fold standardized expression and SSIM is masked spatial SSIM. BreastPathQ errors use the original tumor-cell proportion scale. Wins count improvements over OpenFuse 3-PFM in Pearson (Her2ST) or RMSE (BreastPathQ). Fixed3 adds Virchow2, UNI-v2, and H-optimus-0. The 7-PFM setting also adds CTransPath. Her2ST uses a fixed 50-gene panel selected from the full cohort. Bold marks the best value within each block, excluding win counts.}
\label{tab:patch_regression}
\small
\setlength{\tabcolsep}{3.1pt}
\renewcommand{\arraystretch}{1.08}
\begin{tabular*}{\textwidth}{@{\extracolsep{\fill}}lrrrrrrrrr@{}}
\toprule
 & \multicolumn{4}{c}{Her2ST (50-gene spatial expression)} & \multicolumn{5}{c}{BreastPathQ (tumor cellularity)} \\
\cmidrule(lr){2-5}\cmidrule(l){6-10}
Configuration & Pearson $\uparrow$ & MSE $\downarrow$ & SSIM $\uparrow$ & Wins & RMSE $\downarrow$ & MAE $\downarrow$ & Pearson $\uparrow$ & Spearman $\uparrow$ & Wins \\
\midrule
\multicolumn{10}{@{}l}{\itshape Static Base3 fusion (3-PFM)} \\[1pt]
Meta concat & 0.1634 & 1.2261 & 0.1288 & -- & 0.1092 & 0.0782 & 0.9381 & 0.9454 & -- \\
Meta mean & 0.1636 & \textbf{1.2227} & 0.1272 & -- & 0.1095 & 0.0818 & \textbf{0.9437} & 0.9395 & -- \\
Meta self-attn. & 0.1591 & 1.2784 & 0.1248 & -- & 0.1114 & 0.0791 & 0.9349 & 0.9374 & -- \\
Meta gating & 0.1616 & 1.2231 & 0.1244 & -- & 0.1215 & 0.0906 & 0.9393 & 0.9353 & -- \\
OpenFuse 3-PFM & \textbf{0.1690} & 1.2290 & \textbf{0.1308} & -- & \textbf{0.1070} & \textbf{0.0768} & 0.9420 & \textbf{0.9467} & -- \\
\midrule
\multicolumn{10}{@{}l}{\itshape Zero-retraining insertion with Translator $\times$4} \\[1pt]
+ Virchow2 & 0.1728 & 1.2227 & 0.1340 & 6/8 & 0.1039 & 0.0738 & 0.9450 & 0.9499 & 5/5 \\
+ UNI-v2 & 0.1748 & 1.2172 & 0.1346 & 8/8 & 0.1000 & 0.0710 & \textbf{0.9495} & \textbf{0.9540} & 5/5 \\
+ H-optimus-0 & 0.1737 & 1.2142 & 0.1344 & 8/8 & 0.1048 & 0.0748 & 0.9423 & 0.9484 & 4/5 \\
+ CTransPath & 0.1688 & 1.2252 & 0.1311 & 3/8 & 0.1171 & 0.0843 & 0.9365 & 0.9414 & 0/5 \\
+ Fixed3 (6-PFM) & \textbf{0.1767} & \textbf{1.2126} & \textbf{0.1367} & 8/8 & \textbf{0.0997} & \textbf{0.0702} & 0.9480 & 0.9537 & 5/5 \\
+ All four (7-PFM) & 0.1752 & 1.2148 & 0.1359 & 7/8 & 0.1054 & 0.0747 & 0.9452 & 0.9517 & 2/5 \\
\bottomrule
\end{tabular*}
\end{table*}

\textbf{Patch classification benchmarks.} We evaluate OpenFuse across five public histopathology patch classification benchmarks spanning diverse organs and split protocols (20 splits total): \textbf{TCGA-UT}~\cite{komura2022tcgaut} (31 classes; official train/val/test split across 2 seeds), \textbf{SICAPv2}~\cite{silva2020sicapv2} (4 classes: NC, G3, G4, G5; 4 official folds evaluated on the official test set), \textbf{MHIST}~\cite{wei2021mhist} (2 classes: HP vs.\ SSA; 5-fold stratified CV on the training set evaluated on the official test set), \textbf{BreakHis}~\cite{spanhol2016breakhis} (8 classes; 5 patient-level random splits), and \textbf{UniToPatho}~\cite{barbano2021unitopatho} (6 classes; 4-fold stratified WSI-grouped CV on the training set evaluated on the official test set).

\textbf{Regression benchmarks.} To assess transfer beyond classification, we include two continuous prediction tasks: \textbf{Her2ST}~\cite{andersson2021her2st}, a spatial transcriptomics dataset (13,620 spots, 36 tissue sections, 8 patients) evaluated via 8-fold leave-one-patient-out (LOPO) CV on a fixed panel of 50 highly variable genes (HVGs; selected on the full cohort, so conclusions apply strictly to this fixed panel); and \textbf{BreastPathQ}~\cite{petrick2021breastpathq}, a tumor cellularity benchmark (2,394 training patches, 63 slides) using slide-grouped 5-fold CV evaluated on the public validation set (185 patches, 6 slides).

\textbf{Cross-center OOD benchmark.} We evaluate out-of-distribution generalization on \textbf{CAMELYON17-WILDS}~\cite{bandi2018camelyon17,koh2021wilds}, using the official $96 \times 96$ patches and center split (centers 0, 3, and 4 for training; center 1 for OOD validation; center 2 for OOD testing), averaged over 3 random seeds.

\subsection{Training and Registration Setup}

\begin{table}[t]
\centering
\caption{\textbf{CAMELYON17-WILDS cross-hospital evaluation.} Patch metrics are mean $\pm$ SD (\%) over three seeds on the official OOD test hospital, Center 2. ACC is the primary metric. Calib. ACC uses a threshold selected for each configuration and seed to maximize accuracy on Center 1, then applied to Center 2 probabilities. Fixed3 adds Virchow2, UNI-v2, and H-optimus-0. The 7-PFM setting also adds CTransPath. Bold marks the highest displayed mean in each block.}
\label{tab:camelyon17_wilds_ood}
\footnotesize
\setlength{\tabcolsep}{1.5pt}
\renewcommand{\arraystretch}{1.08}
\begin{tabular*}{\columnwidth}{@{\extracolsep{\fill}}lrrr@{}}
\toprule
Configuration & ACC $\uparrow$ & Calib. ACC $\uparrow$ & AUROC $\uparrow$ \\
\midrule
\multicolumn{4}{@{}l}{\itshape Static Base3 fusion (3-PFM)} \\[1pt]
Meta concat & $97.07 \pm 0.07$ & $96.32 \pm 0.41$ & $99.22 \pm 0.25$ \\
Meta mean & $\mathbf{97.99} \pm 0.04$ & $\mathbf{98.10} \pm 0.02$ & $\mathbf{99.59} \pm 0.06$ \\
Meta self-attn. & $97.61 \pm 0.25$ & $96.70 \pm 0.36$ & $99.58 \pm 0.02$ \\
Meta gating & $97.65 \pm 0.39$ & $96.69 \pm 0.86$ & $99.56 \pm 0.15$ \\
OpenFuse 3-PFM & $97.54 \pm 0.23$ & $97.54 \pm 0.46$ & $\mathbf{99.59} \pm 0.06$ \\
\midrule
\multicolumn{4}{@{}l}{\itshape Zero-retraining insertion with Translator $\times$4} \\[1pt]
+ Virchow2 & $\mathbf{97.72} \pm 0.08$ & $98.27 \pm 0.07$ & $99.67 \pm 0.04$ \\
+ UNI-v2 & $97.67 \pm 0.33$ & $98.25 \pm 0.14$ & $99.66 \pm 0.07$ \\
+ H-optimus-0 & $96.41 \pm 0.67$ & $97.26 \pm 0.80$ & $99.64 \pm 0.05$ \\
+ CTransPath & $97.68 \pm 0.20$ & $97.94 \pm 0.12$ & $99.66 \pm 0.05$ \\
+ Fixed3 (6-PFM) & $97.30 \pm 0.32$ & $98.38 \pm 0.14$ & $\mathbf{99.72} \pm 0.04$ \\
+ All four (7-PFM) & $97.34 \pm 0.28$ & $\mathbf{98.50} \pm 0.08$ & $\mathbf{99.72} \pm 0.04$ \\
\bottomrule
\end{tabular*}
\end{table}

\begin{table*}[t]
\centering
\caption{\textbf{SequenceEncoder parameter cost and linear recoverability.}
(a) Input-layer trainable parameters. The shared encoder uses a biased $80\times 32$-to-$512$ projection. Per-PFM counts include each model's LayerNorm and linear projection. The 10-PFM row is an extrapolation.
(b) Reconstruction of sample-wise LayerNorm features into the original feature dimension from 512-D codes. Results average PFMs within each role, then runs and five datasets equally (20 split/seed runs). PCA-512 uses an orthogonal inverse projection. Trained and randomly initialized frozen SequenceEncoders use Ridge decoders tuned by validation reconstruction MSE.}
\label{tab:sequenceencoder_cost_recovery}
\small
\setlength{\tabcolsep}{4pt}
\renewcommand{\arraystretch}{1.08}
\noindent\makebox[\textwidth][l]{\textbf{(a) Input encoding parameters}}\par\vspace{3pt}
\begin{tabular*}{\textwidth}{@{\extracolsep{\fill}}lrrrr@{}}
\toprule
PFM configuration & Shared SequenceEncoder & Per-PFM Proj. & Params saved & Reduction \\
\midrule
3-PFM (Base3) & 1,311,232 & 1,712,128 & 400,896 & 23.4\% \\
6-PFM (Base3 + Fixed3) & 1,311,232 & 4,608,512 & 3,297,280 & 71.5\% \\
7-PFM (all evaluated PFMs) & 1,311,232 & 5,003,776 & 3,692,544 & 73.8\% \\
10-PFM (7-PFM + $3\times$1536-D PFMs) & 1,311,232 & 7,373,824 & 6,062,592 & 82.2\% \\
\bottomrule
\end{tabular*}
\par\vspace{8pt}
\noindent\makebox[\textwidth][l]{\textbf{(b) Linear recoverability from 512-D features}}\par\vspace{3pt}
\begin{tabular*}{\textwidth}{@{\extracolsep{\fill}}lrrrrrr@{}}
\toprule
& \multicolumn{3}{c}{Reconstruction $R^2$ (\%) $\uparrow$} & \multicolumn{3}{c}{Cosine similarity $\uparrow$} \\
\cmidrule(lr){2-4}\cmidrule(l){5-7}
PFM role & PCA-512 & Trained & Random & PCA-512 & Trained & Random \\
\midrule
Base3 (seen) & 95.36 & 90.08 & 90.15 & 0.985 & 0.968 & 0.968 \\
Unseen 4 PFMs & 94.72 & 89.00 & 88.99 & 0.983 & 0.964 & 0.964 \\
\bottomrule
\end{tabular*}
\end{table*}

\textbf{PFMs and model groupings.} All experiments operate on frozen patch embeddings extracted from seven PFMs. We construct a 3-PFM base set, \textbf{Base3} (UNI-v1, CONCH-v1.5, and Prov-GigaPath), and evaluate zero-retraining dynamic insertion using four unseen PFMs: \textbf{Fixed3} (Virchow2, UNI-v2, and H-optimus-0) and CTransPath.

\textbf{Base and Translator training.} All upstream PFMs remain frozen throughout. In the first stage, we train the shared \texttt{SequenceEncoder} and fusion backbone on the Base3 embeddings using full training with gradient-isolated Unique/Reject auxiliary branches, while adopting \textbf{Common-Only} inference that discards auxiliary branches at test time with zero overhead. In the second stage, we freeze the trained base model and train the \texttt{Translator} strictly on Base3 and the source training data, optimizing a joint objective of task supervision (label-smoothed cross-entropy or MSE) and prediction consistency with the frozen shared head. Base fusion models are optimized with AdamW~\cite{loshchilov2019adamw} and cosine annealing~\cite{loshchilov2017sgdr} (selecting checkpoints on validation), whereas \texttt{Translator} is trained with AdamW at a fixed learning rate for 900 steps.

\textbf{Zero-retraining PFM registration.} At deployment, both the base model and \texttt{Translator} remain completely frozen. Unseen PFMs are registered strictly in evaluation mode without any parameter updates, using a fixed set of paired unlabeled reference samples from the training set. We evaluate both single-view ($\times 1$) and parameter-free multi-view ($\times 4$) registration, where $\times 4$ averages aligned embeddings across the original channel order and three fixed channel permutations.

\subsection{Evaluation Protocol and Metrics}

\begin{table*}[t]
\centering
\caption{\textbf{Translator component ablations, rotation invariance, and multi-view trade-off.}
Results are equal-weight means over the five patch classification benchmarks (20 splits) with frozen Base3 weights and Common-Only inference.
\textbf{(a)} Only the Translator is retrained under the matched 900-step protocol (Fixed3 adds Virchow2, UNI-v2, and H-optimus-0).
\textbf{(b)} Using the default frozen Translator, each unseen PFM is re-registered after applying identical channel permutations and random 32-D block-orthogonal transforms $Q$ to both reference samples and test features (averaged over three $Q$ seeds; Gain = Translator $\times 1$ minus Direct).
\textbf{(c)} Multi-view registration trade-off on Fixed3; Positive counts positive gains across the 15 PFM--dataset pairs, Mean $\Delta$ACC is in percentage points, and latency is per PFM.}
\label{tab:translator_final_controls}
\small
\setlength{\tabcolsep}{3.2pt}
\renewcommand{\arraystretch}{1.08}
\noindent\makebox[\textwidth][l]{\textbf{(a) Fixed3 component ablations}}\par\vspace{3pt}
\begin{tabular*}{\textwidth}{@{\extracolsep{\fill}}lrrrrr@{}}
\toprule
 & $\times$1 & \multicolumn{4}{c}{$\times$4} \\
\cmidrule(lr){2-2}\cmidrule(l){3-6}
Translator configuration & ACC (\%) $\uparrow$ & ACC (\%) $\uparrow$ & BACC (\%) $\uparrow$ & Macro-F1 (\%) $\uparrow$ & Macro-AUC (\%) $\uparrow$ \\
\midrule
Default Translator & 73.17 & 73.30 & 66.42 & 65.30 & 92.52 \\
Full Translator (retrained) & 73.18 & 73.37 & 66.58 & 65.46 & 92.59 \\
Unidirectional attention & 73.12 & 73.37 & 66.52 & 65.44 & 92.51 \\
w/o six-step residual refinement & 72.96 & 72.96 & 65.15 & 64.52 & 92.41 \\
w/o KL consistency & 73.32 & 73.45 & 66.50 & 65.52 & 92.48 \\
\bottomrule
\end{tabular*}
\par\vspace{8pt}
\noindent\makebox[\textwidth][l]{\textbf{(b) Single-PFM insertion under block-orthogonal rotation}}\par\vspace{3pt}
\begin{tabular*}{\textwidth}{@{\extracolsep{\fill}}lrrrrrrr@{}}
\toprule
& \multicolumn{2}{c}{Direct ACC (\%) $\uparrow$} & \multicolumn{2}{c}{Translator $\times$1 ACC (\%) $\uparrow$} & \multicolumn{2}{c}{Alignment gain (pp) $\uparrow$} & \\
\cmidrule(lr){2-3}\cmidrule(lr){4-5}\cmidrule(lr){6-7}
Unseen PFM (dim.) & Original & Rotated & Original & Rotated & Original & Rotated & $Q$ range (\%) \\
\midrule
CTransPath (768) & 71.17 & 70.97 & 71.25 & 71.24 & $+0.09$ & $+0.27$ & 71.17--71.32 \\
UNI-v2 (1,536) & 70.69 & 70.80 & 72.85 & 72.72 & $+2.16$ & $+1.92$ & 72.57--72.82 \\
Virchow2 (2,560) & 71.16 & 70.92 & 72.50 & 72.60 & $+1.33$ & $+1.68$ & 72.49--72.71 \\
\bottomrule
\end{tabular*}
\par\vspace{8pt}
\noindent\makebox[\textwidth][l]{\textbf{(c) Multi-view registration trade-off}}\par\vspace{3pt}
\begin{tabularx}{\textwidth}{@{}l*{7}{>{\raggedleft\arraybackslash}X}@{}}
\toprule
Views & Fixed3 ACC $\uparrow$ & BACC $\uparrow$ & Macro-F1 $\uparrow$ & Macro-AUC $\uparrow$ & Positive & Mean $\Delta$ACC $\uparrow$ & ms/PFM $\downarrow$ \\
\midrule
$\times 1$ & 73.17 & 66.01 & 65.00 & 92.47 & 13/15 & $+0.95$ & \textbf{11.75} \\
$\times 2$ & 73.31 & 66.35 & 65.27 & 92.48 & 15/15 & $+1.01$ & 21.10 \\
\rowcolor{gray!12}$\times 4$ (default) & 73.30 & 66.42 & 65.30 & 92.52 & 15/15 & $+1.06$ & 39.72 \\
$\times 8$ & \textbf{73.34} & \textbf{66.44} & \textbf{65.33} & \textbf{92.53} & 15/15 & $\mathbf{+1.07}$ & 76.76 \\
\bottomrule
\end{tabularx}
\end{table*}

We structure our evaluation around three questions: (i) closed-set fusion quality compared against patch-level Meta Encoder baselines (concat, mean, self-attention, and gating) trained on identical frozen inputs; (ii) zero-retraining extensibility when inserting unseen PFMs via \texttt{Translator}; and (iii) generalization to regression and cross-center OOD regimes.

For patch classification, we report \textbf{ACC} as the primary metric alongside BACC, Macro-F1, and Macro-AUC, reporting equal-weight dataset means (each dataset first averaged over its splits). For \textbf{Her2ST}, we report gene-wise mean Pearson correlation, Top-10 Pearson, standardized MSE, and 2D masked spatial SSIM~\cite{wang2004ssim}. For \textbf{BreastPathQ}, we use \textbf{RMSE} on the $[0, 1]$ scale as the primary metric, complemented by MAE, Pearson, and Spearman correlations. For \textbf{CAMELYON17-WILDS}, we report official OOD \textbf{ACC} (default threshold, averaged over 3 seeds) as the primary metric, alongside \textbf{calibrated ACC} (threshold selected on OOD validation Center 1 per configuration and seed to maximize accuracy, then applied to Center 2) and \textbf{AUROC} to separate ranking quality from cross-hospital threshold shift.

\subsection{Main Results and Zero-Retraining Plug-and-Play}

\begin{figure}[t]
  \centering
  \makebox[\columnwidth][c]{\includegraphics[width=1.08\columnwidth]{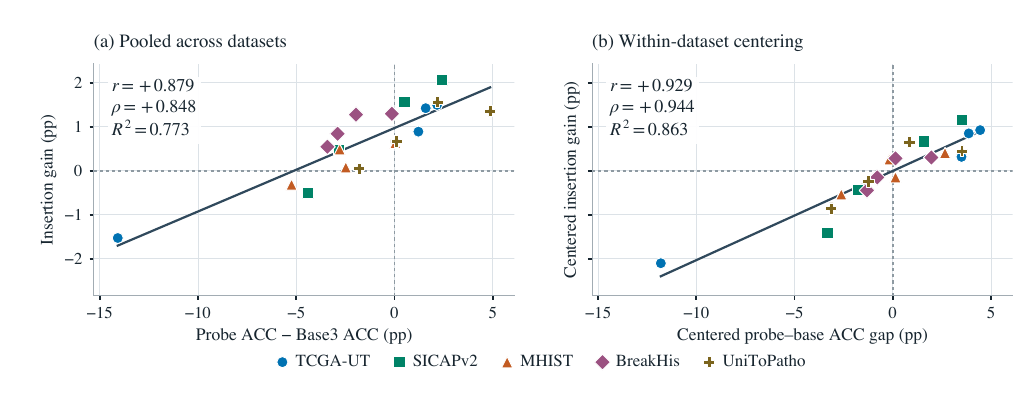}}
  \caption{\textbf{Zero-retraining insertion gain strongly correlates with unseen PFM strength.} Each point denotes one of the four unseen PFMs (Virchow2, UNI-v2, H-optimus-0, and CTransPath) inserted into the frozen Base3 model via Translator ($\times 4$) on one of the five patch classification benchmarks ($n = 20$ dataset--PFM pairs). (a) Pooled across datasets: Insertion gain ($\Delta\text{ACC}$) versus the linear-probe accuracy gap relative to Base3 ($r = 0.879$, $\rho = 0.848$, $R^2 = 0.773$; dataset-cluster bootstrap 95\% CI $[0.677, 0.965]$). (b) Within-dataset centering: Removing per-dataset means isolates the within-dataset ranking across unseen PFMs ($r = 0.929$, $\rho = 0.944$).}
  \label{fig:gen1_correlation}
\end{figure}

\begin{table*}[t]
\centering
\caption{\textbf{Common-Unique disentanglement and auxiliary-branch ablations.}
Results are equal-weight means (\%) over the five patch classification benchmarks (20 splits).
\textbf{(a)} Role of the Unique branch during training and inference under the matched 900-step multi-view Translator ($\times 4$) protocol; Pos.\ counts positive single-PFM insertions across the 15 Fixed3--dataset pairs, Mean $\Delta$ACC is in percentage points, and HC err.\ denotes Fixed3 high-confidence error (confidence $> 0.8$).
\textbf{(b)} Auxiliary-branch component ablations on Base3 evaluated under Full inference with matched seeds, optimizer, learning rate, and validation cross-entropy checkpointing; Common ACC separately evaluates the Common branch.}
\label{tab:common_unique_ablations}
\small
\setlength{\tabcolsep}{3.2pt}
\renewcommand{\arraystretch}{1.08}
\noindent\makebox[\textwidth][l]{\textbf{(a) Role of Unique during training and inference}}\par\vspace{3pt}
\begin{tabularx}{\textwidth}{@{}l*{6}{>{\raggedleft\arraybackslash}X}@{}}
\toprule
Train $\to$ inference & 3-PFM ACC $\uparrow$ & Fixed3 ACC $\uparrow$ & 7-PFM ACC $\uparrow$ & Pos. (15 pairs) & Mean $\Delta$ACC $\uparrow$ & HC err. $\downarrow$ \\
\midrule
Full $\to$ Full & 71.40 & 73.16 & 72.62 & \textbf{15/15} & $+1.01$ & 4.91 \\
\rowcolor{gray!12}Full $\to$ Common-Only & 71.51 & \textbf{73.30} & \textbf{72.83} & \textbf{15/15} & $\mathbf{+1.06}$ & \textbf{3.76} \\
w/o Unique $\to$ Common-Only & \textbf{71.57} & 73.22 & 72.76 & 14/15 & $+0.84$ & 3.89 \\
\bottomrule
\end{tabularx}
\par\vspace{8pt}
\noindent\makebox[\textwidth][l]{\textbf{(b) Auxiliary-branch component ablations on Base3 (Full inference)}}\par\vspace{3pt}
\begin{tabular*}{\textwidth}{@{\extracolsep{\fill}}lrrrrrr@{}}
\toprule
Configuration & ACC $\uparrow$ & BACC $\uparrow$ & Macro-F1 $\uparrow$ & Macro-AUC $\uparrow$ & HC err. $\downarrow$ & Common ACC $\uparrow$ \\
\midrule
\textbf{OpenFuse (Full)} & \textbf{71.40} & \textbf{65.07} & \textbf{63.81} & \textbf{91.47} & \textbf{5.40} & \textbf{71.51} \\
w/o Reject & 70.93 & 64.35 & 63.06 & 91.33 & 5.54 & 71.42 \\
w/o Detach & 71.17 & 64.42 & 63.27 & 91.37 & 5.41 & 71.49 \\
w/o Stay & 70.94 & 64.57 & 63.27 & 91.32 & 5.77 & 71.32 \\
w/o Prior & 71.19 & 63.18 & 62.31 & 91.20 & 6.61 & 71.11 \\
w/o Residual Loss & 70.94 & 64.56 & 63.26 & 91.38 & 7.28 & 71.34 \\
\bottomrule
\end{tabular*}
\end{table*}

\textbf{Closed-set fusion comparison.} Table~\ref{tab:gen1_meta_main} compares OpenFuse against four fixed-projection Meta Encoder baselines under the matched 3-PFM (\texttt{Base3}) closed-set setting across the five patch classification benchmarks. Even without dynamic extension, OpenFuse outperforms all baselines on average across every metric, achieving \textbf{71.51\% ACC}, \textbf{64.86\% BACC}, \textbf{63.64\% Macro-F1}, and \textbf{91.61\% Macro-AUC}---surpassing the strongest baseline (Meta concat, 71.40\% ACC and 91.28\% Macro-AUC) while avoiding per-PFM projection heads. More importantly, whereas static baselines require full retraining to incorporate new models, plugging \texttt{Fixed3} into the frozen \texttt{Base3} model via \texttt{Translator} ($\times 4$) with zero parameter updates boosts performance to \textbf{73.30\% ACC (+1.79 pp)}, \textbf{66.42\% BACC (+1.56 pp)}, \textbf{65.30\% Macro-F1 (+1.66 pp)}, and \textbf{92.52\% Macro-AUC (+0.91 pp)}.

\textbf{Single- and multi-PFM zero-retraining insertion.} Table~\ref{tab:gen1_single_multi_hotplug} breaks down the zero-retraining extensibility of OpenFuse under both single-PFM insertion and multi-PFM stacking. When inserting a single unseen PFM into the frozen \texttt{Base3} model, stronger next-generation PFMs yield consistent and substantial gains across all metrics (\textbf{15/15 positive ACC gains} across the 3 PFMs $\times$ 5 datasets): \textbf{+UNI-v2} delivers the largest single-model jump (\textbf{72.88\% ACC, +1.37 pp}), followed by \textbf{+Virchow2} (\textbf{72.66\%, +1.15 pp}) and \textbf{+H-optimus-0} (\textbf{72.16\%, +0.65 pp}). In contrast, inserting the earlier and weaker \textbf{CTransPath} slightly reduces accuracy (\textbf{71.22\%, $-0.29$ pp}). Under multi-PFM stacking, OpenFuse effectively compounds complementary gains: combining \textbf{Virchow2 + UNI-v2} reaches the highest overall performance (\textbf{73.34\% ACC, +1.83 pp; 65.53\% Macro-F1}), while \textbf{+Fixed3} achieves a comparable \textbf{73.30\% ACC (+1.79 pp)}. Notably, even when the weaker CTransPath is stacked alongside \texttt{Fixed3} (all four unseen PFMs, 7 PFMs total), OpenFuse still retains a strong \textbf{+1.32 pp} gain over \texttt{Base3} (72.83\% ACC), demonstrating robustness against weaker incoming representations.

\textbf{Insertion gains track unseen PFM strength.} To understand why stronger PFMs yield larger gains while CTransPath causes a minor drop, Fig.~\ref{fig:gen1_correlation} analyzes the relationship between zero-retraining insertion gain ($\Delta\text{ACC}$) and each unseen PFM's relative standalone strength (measured by linear-probe accuracy relative to \texttt{Base3}). Both pooled across datasets (Fig.~\ref{fig:gen1_correlation}(a), $r = 0.879$, $\rho = 0.848$, dataset-cluster bootstrap 95\% CI $[0.677, 0.965]$) and after within-dataset centering (Fig.~\ref{fig:gen1_correlation}(b), $r = 0.929$, $\rho = 0.944$), insertion gain exhibits a strong positive correlation with relative PFM strength. This monotonic relationship confirms that \texttt{Translator} faithfully preserves the intrinsic discriminative quality of unseen PFMs---rewarding stronger representations and accurately reflecting weaker ones---rather than producing spurious gains from random feature perturbations.

\subsection{Generalization Beyond Classification}

\textbf{Continuous regression tasks.} To verify that OpenFuse is not restricted to categorical classification heads, Table~\ref{tab:patch_regression} evaluates closed-set fusion and zero-retraining insertion on two continuous prediction benchmarks: spatial transcriptomics (\textbf{Her2ST}) and tumor cellularity estimation (\textbf{BreastPathQ}). Even under the static 3-PFM (Base3) setting, OpenFuse outperforms all four Meta baselines on the primary metrics of both tasks (achieving \textbf{0.1690} Pearson and \textbf{0.1308} spatial SSIM on Her2ST, and \textbf{0.1070} RMSE vs.\ 0.1092 for the strongest baseline, Meta concat, on BreastPathQ). More importantly, plugging \texttt{Fixed3} into the frozen \texttt{Base3} model via \texttt{Translator} ($\times 4$) without parameter updates yields consistent improvements. Specifically, on \textbf{Her2ST}, \texttt{+Fixed3} raises gene-wise mean Pearson correlation from \textbf{0.1690} to \textbf{0.1767}, reduces standardized MSE from \textbf{1.2290} to \textbf{1.2126}, and improves spatial SSIM from \textbf{0.1308} to \textbf{0.1367}, achieving an \textbf{8/8 patient-level win rate} over \texttt{Base3}. On \textbf{BreastPathQ}, \texttt{+Fixed3} further lowers RMSE from \textbf{0.1070} to \textbf{0.0997}, improving over \texttt{Base3} across all \textbf{5 training folds}. These results confirm that our shared \texttt{SequenceEncoder} and zero-retraining alignment mechanism generalize seamlessly to continuous regression targets.

\textbf{Cross-hospital OOD generalization.} Table~\ref{tab:camelyon17_wilds_ood} evaluates out-of-distribution robustness on the unseen test hospital (Center 2) of \textbf{CAMELYON17-WILDS}. Under the static 3-PFM (\texttt{Base3}) setting, OpenFuse matches the strongest Meta baseline in ranking quality (\textbf{99.59\% AUROC}) with competitive default-threshold accuracy (\textbf{97.54\% ACC}). When dynamically inserting unseen PFMs via \texttt{Translator} ($\times 4$) with frozen weights, every insertion configuration improves OOD ranking quality over \texttt{Base3}, with \textbf{+Fixed3 (6-PFM)} and \textbf{+All four (7-PFM)} both elevating AUROC to \textbf{99.72\%}. While default-threshold ACC exhibits minor fluctuations under cross-hospital probability shift (e.g., \textbf{97.72\%} for \texttt{+Virchow2} and \textbf{97.30\%} for \texttt{+Fixed3}), calibrating the decision threshold on the OOD validation hospital (Center 1) reveals substantial and consistent gains: \textbf{Calib.\ ACC} rises from \textbf{97.54\%} (\texttt{Base3}) to \textbf{98.38\%} (\texttt{+Fixed3}) and \textbf{98.50\%} (\texttt{+All four}), clearly surpassing all static 3-PFM baselines (best: Meta mean at 98.10\%). This separation confirms that zero-retraining PFM insertion genuinely strengthens OOD discriminative representations rather than merely shifting uncalibrated decision boundaries.

\subsection{Ablation Studies and Efficiency Analysis}

\textbf{SequenceEncoder: $O(1)$ parameter efficiency and geometric fidelity.} Because \texttt{SequenceEncoder} is shared across arbitrary feature dimensions, its input encoding cost remains fixed at \textbf{1.31M parameters} ($O(1)$ with respect to the number of PFMs; Table~\ref{tab:sequenceencoder_cost_recovery}(a)), reducing input-layer parameters by \textbf{23.4\%}, \textbf{71.5\%}, and \textbf{73.8\%} for 3, 6, and 7 PFMs, respectively (and a projected \textbf{82.2\%} for 10 PFMs). To verify that dimension unification preserves discriminative geometry, we evaluate linear reconstructability from the unified 512-D embeddings back to per-sample LayerNorm-normalized raw features across the five benchmarks (Table~\ref{tab:sequenceencoder_cost_recovery}(b)). \texttt{SequenceEncoder} achieves an average linear reconstruction $R^2$ of \textbf{90.08\%} on seen \texttt{Base3} PFMs and \textbf{89.00\%} on the four unseen PFMs (cosine similarities of \textbf{0.968} and \textbf{0.964})---trailing a training-fitted PCA-512 reference ($95.36\% / 94.72\%$ $R^2$, $0.985 / 0.983$ CosSim) by only \textbf{5.28 / 5.72 pp} in $R^2$ and \textbf{0.017 / 0.019} in cosine similarity. Moreover, the reconstruction gap between seen and unseen PFMs is minimal, and the trained encoder performs nearly identically to an architecturally matched randomly frozen projection (\texttt{Base3}: 90.08\% vs.\ 90.15\%, $-0.07$ pp; unseen 4 PFMs: 89.00\% vs.\ 88.99\%, $+0.01$ pp; identical CosSim), confirming that the shared front-end does not overfit to \texttt{Base3}-specific channels and serves as a robust, universal compression interface.

\textbf{Translator: component ablations, orthogonal invariance, and view trade-off.} We dissect \texttt{Translator} along three axes (Table~\ref{tab:translator_final_controls}). First, in component ablations, the \textbf{6-step residual refinement} proves most critical: removing it drops $\times 4$ insertion performance by \textbf{0.41 pp} in ACC, \textbf{1.43 pp} in BACC, and \textbf{0.94 pp} in Macro-F1. By contrast, replacing bidirectional attention with unidirectional attention (unchanged ACC; $-0.06/-0.08$ pp in BACC/AUC) or removing the \textbf{KL consistency loss} ($+0.08$ pp ACC; $-0.08/-0.11$ pp in BACC/AUC) is largely neutral on overall accuracy, acting primarily as mild regularization for class balance and ranking. Second, to test whether \texttt{Translator} memorizes raw coordinate axes or aligns intrinsic geometry, we apply identical channel permutations and random 32-D block-orthogonal transformations $Q$ to both reference samples and test features across three unseen PFMs and three random seeds. Single-view \texttt{Translator} ($\times 1$) remains virtually invariant---CTransPath ($71.25\% \to 71.24\%$), UNI-v2 ($72.85\% \to 72.72\%$), and Virchow2 ($72.50\% \to 72.60\%$)---with cross-seed fluctuations bounded within \textbf{\boldmath $\pm 0.15$ pp}, confirming that alignment captures block-orthogonal invariant geometric structure. Third, across registration views, even single-view ($\times 1$) achieves \textbf{+0.95 pp} average $\Delta\text{ACC}$ (\textbf{13/15} positive) in just \textbf{11.75 ms/PFM}. Expanding to $\times 2$ reaches \textbf{15/15} positive gains and lifts BACC by \textbf{+0.34 pp}, while \textbf{\boldmath $\times 4$} nearly saturates all metrics (\textbf{73.30\% ACC}, \textbf{66.42\% BACC}, \textbf{+1.06 pp} average single-insertion $\Delta\text{ACC}$) at \textbf{39.72 ms/PFM}. Scaling further to $\times 8$ nearly doubles registration latency (\textbf{76.76 ms/PFM}) for a marginal \textbf{+0.01--0.04 pp} gain, validating \textbf{\boldmath $\times 4$} as the optimal accuracy-efficiency operating point.

\textbf{Common-Unique disentanglement: denoising, calibration, and zero-overhead inference.} During training (Table~\ref{tab:common_unique_ablations}), the gradient-isolated \texttt{Unique} branch and \texttt{Reject} gate absorb PFM-specific residuals and noise, encouraging a cleaner and more generalizable \texttt{Common} representation; at inference, discarding \texttt{Unique} incurs \textbf{zero extra overhead}, reduces high-confidence errors ($>0.8$, HC err.) by \textbf{23\%--24\% relative}, and improves cross-PFM single-insertion win rate from \textbf{14/15 (+0.84 pp)} without the Unique branch to \textbf{15/15 (+1.06 pp)}. Across auxiliary-branch component ablations (evaluated under \texttt{Full} inference to directly isolate each component's effect), OpenFuse (Full) achieves the best result across all five evaluated metrics (ACC, BACC, Macro-F1, Macro-AUC, and HC err.), and removing any single component degrades performance. Specifically, \textbf{Prior} is most critical for class balance and ranking (removing it drops BACC by \textbf{1.89 pp}, Macro-F1 by \textbf{1.50 pp}, and Macro-AUC by \textbf{0.27 pp}); \textbf{Residual Loss} is essential for calibration (removing it raises HC err.\ from \textbf{5.40\%} to \textbf{7.28\%}, +1.88 pp); \textbf{Reject} and \textbf{Stay} contribute the largest ACC gains (\textbf{+0.47 pp} and \textbf{+0.46 pp}, respectively); and \textbf{Detach} improves minority-class balance (\textbf{+0.65 pp} BACC, \textbf{+0.54 pp} Macro-F1). Across all ablations, the \texttt{Common} branch consistently maintains strong accuracy (\textbf{71.11\%--71.51\%}), supporting its use for robust downstream inference.

\section{Conclusion and Limitations}

We introduced \textbf{OpenFuse}, a zero-retraining, plug-and-play framework for multi-PFM fusion in computational pathology. By unifying arbitrary embedding dimensions through a shared $O(1)$-parameter \texttt{SequenceEncoder}, aligning unseen foundation models in evaluation mode through a frozen \texttt{Translator}, and isolating PFM-specific noise via gradient-detached \texttt{Common-Unique} disentanglement with zero-overhead \texttt{Common-Only} inference, OpenFuse breaks the static closed-set bottleneck of conventional fusion methods. Across five patch classification benchmarks, OpenFuse outperforms all fixed-projection Meta baselines on average under the matched \texttt{Base3} setting (\textbf{71.51\% ACC}) and achieves an additional \textbf{+1.79 pp} gain (\textbf{73.30\% ACC}) when dynamically inserting \texttt{Fixed3} with zero parameter updates at a registration cost of \textbf{39.72 ms/PFM}. Beyond classification, zero-retraining insertion consistently transfers to continuous regression (\textbf{Her2ST} and \textbf{BreastPathQ}) and cross-hospital OOD generalization (\textbf{CAMELYON17-WILDS}, lifting AUROC to \textbf{99.72\%} and calibrated ACC to \textbf{98.38\%--98.50\%}).

\textbf{Limitations.} Despite its strong extensibility, OpenFuse has three primary limitations. First, zero-retraining registration requires a small set of unlabeled \textbf{reference samples}; although the base target $\mathbf{T}$ is pre-cached so that registering a new PFM requires only a single forward pass of the incoming model over those samples, deployment still assumes access to this shared unlabeled pool. Second, because \texttt{Translator} faithfully preserves the intrinsic discriminative quality of unseen PFMs, inserting a substantially weaker model alone (e.g., CTransPath) can slightly degrade accuracy, pointing toward automated quality-aware gating or unsupervised model selection as valuable future directions. Third, our current framework operates solely on frozen visual patch embeddings; extending zero-retraining plug-and-play integration to \textbf{vision-language foundation models}---to jointly leverage textual encoders, clinical reports, or prompt-guided semantics---and to \textbf{slide-level MIL aggregation} remains an open and promising direction.

\section*{Broader Impact}

This work advances machine learning for computational pathology by enabling seamless, zero-retraining integration of newly released pathology foundation models (PFMs) into existing fusion systems. From a practical and environmental standpoint, eliminating the need to repeatedly retrain downstream fusion architectures as stronger PFMs emerge substantially reduces computational overhead and energy consumption, lowering the barrier for resource-constrained clinical research laboratories to adopt state-of-the-art representations. From a clinical safety perspective, OpenFuse is intended strictly as a research framework and is not suitable for direct clinical deployment without rigorous prospective validation. Because our method operates on frozen upstream PFMs, it may inherit demographic biases or domain shifts present in their pretraining corpora; thorough fairness auditing, hospital-specific calibration, and regulatory approval are essential prior to any clinical translation.

\clearpage
\bibliographystyle{plainnat}
\bibliography{main}

\end{document}